\documentclass[final,journal,letterpaper,twocolumn]{IEEEtran}

\ifCLASSINFOpdf
  \usepackage[pdftex]{graphicx}
  \graphicspath{{./figures/}}
  \DeclareGraphicsExtensions{.eps,.pdf,.jpeg,.png,.tif}
\else
\fi

\usepackage{amsmath}
\usepackage{amsfonts}
\usepackage{bm}
\usepackage{algorithm,algorithmic}
\usepackage{booktabs}
\usepackage{xcolor}
\usepackage{xurl}
\usepackage{array}
\usepackage{xfrac}
\usepackage{threeparttable}
\usepackage{multirow}
\usepackage{multicol}
\usepackage{rotating}
\usepackage{changepage}
\usepackage{lineno}
\usepackage{makecell}
\usepackage{cite}
\usepackage{subcaption}
\usepackage{hyperref}
\usepackage{placeins}
\newcommand{\lia}[1]{\textcolor{black}{#1}}

\newcolumntype{P}[1]{>{\centering\arraybackslash}p{#1}}

\begin{document}
\flushbottom

\title{Can We Merge Multiple MLLMs for Comprehensive Earth Observation? \\A Benchmark of Model Merging in Remote Sensing}

\author{
Qingyu~Li\textsuperscript{*} ~\IEEEmembership{IEEE Member, }
Lichao~Mou

\thanks{Q.~Li is with School of Science and Engineering, The Chinese University of Hong Kong (Shenzhen), 518172 Shenzhen, China (email: liqingyu@cuhk.edu.cn)}
\thanks{L.~Mou is with Data Science in Earth Observation, Technische Universit{\"a}t M{\"u}nchen (TUM), 80333 Munich, Germany (email:lichao.mou@tum.de)}
\thanks{\textsuperscript{*}Corresponding author: Qingyu Li.}

}

%
%

\markboth{submitted to IEEE, 2026}
{A. B \MakeLowercase{\textit{et al.}}}
%

\maketitle

\begin{abstract}
Recent multimodal large language models (MLLMs) have achieved remarkable progress in the general domain, motivating their adaptation to Earth observation (EO). However, real-world EO missions often require comprehensive capabilities across diverse tasks. Retraining a unified EO MLLM is computationally expensive and difficult to scale, while maintaining multiple specialized models increases storage, memory, maintenance, and deployment costs. In this context, model merging offers a promising alternative by integrating multiple specialized models into a single model without retraining from scratch. Despite rapid progress in natural language processing and computer vision, the effectiveness of model merging for EO MLLMs remains largely unexplored. In this work, we present the first systematic study of model merging for EO MLLMs in the parameter-efficient setting. We construct a new benchmark consisting of 12 EO image-language understanding datasets organized into two groups: a Resolution Set (EO-Res) covering six spatial resolutions from 30~m to 0.01~m, and a Modality Set (EO-Mod) covering six data modalities, including optical imagery, synthetic aperture radar (SAR) imagery, infrared imagery, OpenStreetMap maps, normalized digital surface model (nDSM), and street-view imagery. \lia{For each base MLLM, we independently fine‑tune 12 LoRA adapters and conduct a systematic evaluation of representative merging techniques across three spaces: Full, KnOTS, and Core. Across different backbones, our findings indicate that while EO model merging is achievable, it proves substantially more challenging than its general‑domain counterpart.} Overall, this work provides the first benchmark and empirical study of model merging for EO MLLMs, offering practical insights into when and how unified EO model deployment through merging can succeed.
\end{abstract}



\section{Introduction}

Multimodal large language models (MLLMs) have achieved remarkable progress in the general domain by integrating visual perception with language understanding and reasoning \cite{liu2023visual,yin2024survey}. Motivated by these advances, the remote sensing community has begun to adapt MLLMs to Earth observation (EO), aiming to build interactive systems that can understand remote sensing imagery, answer user queries, and support decision-making in diverse EO applications. Recent studies have explored MLLMs for a broad spectrum of scenarios \cite{kuckreja2024geochat, hu2025rsgpt, ou2025geopix}, including agriculture monitoring \cite{wu2025farmseg_vlm}, urban understanding \cite{xuan2026dynamicvl,feng2025urbanllava}, environmental assessment, and disaster management\cite{wang2026disasterm3,chen2026rscc}. While these efforts highlight the promise of MLLMs for EO, most existing models are still developed or adapted for specific application scenarios, data conditions, or sensor configurations.

\lia{Compared with general-domain vision-language scenarios, real-world EO missions often require more comprehensive and specialized capabilities due to the intrinsic heterogeneity of EO data. EO observations differ not only in semantic content, but also in sensing physics, spatial resolution, spectral characteristics, imaging geometry, viewing conditions, and representation forms. Such heterogeneity leads to substantial discrepancies across EO tasks, sensors, and scenarios, making it difficult for a single model to achieve robust and comprehensive EO understanding. Consequently, different EO tasks may involve diverse observations, multiple reasoning objectives, and heterogeneous data conditions. A single deployment scenario may therefore require multiple specialized MLLMs to jointly provide the capabilities needed for reliable EO understanding and decision support.}

A straightforward way to obtain such comprehensive capability is to retrain a unified EO MLLM by jointly optimizing it on all relevant tasks and data sources. However, this strategy is often impractical, as retraining is expensive, time-consuming, and limits scalability when new EO capabilities are continuously added. An alternative is to maintain multiple specialized MLLMs, each tailored to a particular EO application or data condition. Although this strategy avoids the need to repeatedly retrain a unified model, deploying multiple specialized MLLMs introduces substantial practical burdens, including increased storage and memory costs, more complex maintenance, and the need for model selection or orchestration at inference time. These challenges call for a more efficient approach to building unified EO MLLMs. Model merging provides such a route \cite{yang2026model}: by integrating multiple specialized models directly in parameter space, it enables a single deployable model to inherit diverse EO capabilities with no additional training.

Model merging has recently attracted growing attention in both natural language processing and computer vision. Early studies, such as task arithmetic (TA) \cite{ilharcoediting}, show that task-specific parameter updates, often referred to as task vectors, can be linearly combined to produce a multitask model. Building on this formulation, subsequent methods focus on mitigating interference among merged updates. TIES \cite{yadav2023ties} resolves sign conflicts among task vectors, whereas DARE-TIES \cite{yu2024language} improves robustness through parameter dropping and rescaling before merging. More recent approaches move beyond simple parameter-wise combination. TSV \cite{gargiulo2025task} and Iso-C \cite{marczakno} exploit low-rank structure, singular vector information, or isotropic corrections to better preserve task-specific knowledge during merging. As large models are often adapted through parameter-efficient fine-tuning, especially Low-Rank Adaptation (LoRA) \cite{hu2022lora}, model merging in the low-rank adaptation setting has emerged as an important yet distinct problem. Unlike full-parameter merging, LoRA-based merging operates on independently learned low-rank updates attached to a shared backbone. These updates may be poorly aligned in the original parameter space, leading to strong interference when directly combined. RobustMerge \cite{zengrobustmerge} studies this problem for LoRA adapters and argues that maintaining direction robustness in low-rank space is crucial for effective merging. This line of work has further motivated subspace-based approaches. KnOTS \cite{stoica2024model} improves compatibility by projecting reconstructed low-rank updates into a shared aligned subspace obtained via singular value decomposition. However, it still requires operations over full-size update matrices, which can be computationally expensive. Core Space \cite{panariello2025accurate} goes one step further by performing merging directly in a compact low-rank representation derived from shared reference bases, thereby retaining the alignment benefits of subspace-based merging while substantially improving efficiency. Taken together, these advances suggest that model merging is a promising route toward unified deployment, while also highlighting that its effectiveness depends strongly on both the merging operator and the choice of merging space.

Despite this rapid progress, the applicability of model merging to EO remains largely unexplored. Compared with typical natural image benchmarks, EO data are far more heterogeneous, involving not only semantic variation but also substantial differences in sensing physics, imaging geometry, and spatial scale. It therefore remains unclear whether model merging methods developed for natural language processing and computer vision can transfer effectively to EO MLLMs. To answer this question, we present the first systematic study of model merging for EO MLLMs in the parameter-efficient setting. Specifically, we construct a benchmark of EO image-language understanding datasets, where each sample combines an EO observation with a text prompt and a target output. The benchmark contains 12 datasets organized into two groups: (1) a Resolution Set, denoted as EO-Res, with six datasets corresponding to spatial resolutions of 30 m, 10 m, 0.3 m, 0.15 m, 0.08 m, and 0.01 m; and (2) a Modality Set, denoted as EO-Mod, with six datasets corresponding to optical imagery, SAR imagery, infrared imagery, OpenStreetMap (OSM) maps, normalized digital surface models (nDSM), and street-view imagery. \lia{For each base MLLM, we fine-tune one LoRA adapter for each dataset, resulting in 12 adapters in total. We then systematically evaluate representative state-of-the-art merging methods under both cross-resolution and cross-modality settings for different base MLLMs.}

The contributions of this work are summarized as follows:
\begin{itemize}
\item We construct the first EO benchmark for model merging, covering six spatial resolutions from 30 m to 0.01 m and six modalities, namely optical imagery, SAR imagery, infrared imagery, OSM maps, nDSM, and street-view imagery.

\item \lia{ We train 12 EO-specific LoRA adapters on the proposed benchmark for each MLLM backbone, providing reusable resources for future research on model merging and unified EO MLLM deployment.}

\item We provide the first systematic evaluation of model merging methods for EO MLLMs, benchmarking representative methods and analyzing their behavior under various scenarios.

\item We offer practical insights into when and how model merging works in EO, highlighting the impact of resolution gaps and modality diversity on downstream performance.
\end{itemize}

\section{Benchmark}

\subsection{Data Construction}

\begin{figure*}[!t]
  \centering
  \includegraphics[width=1\textwidth]{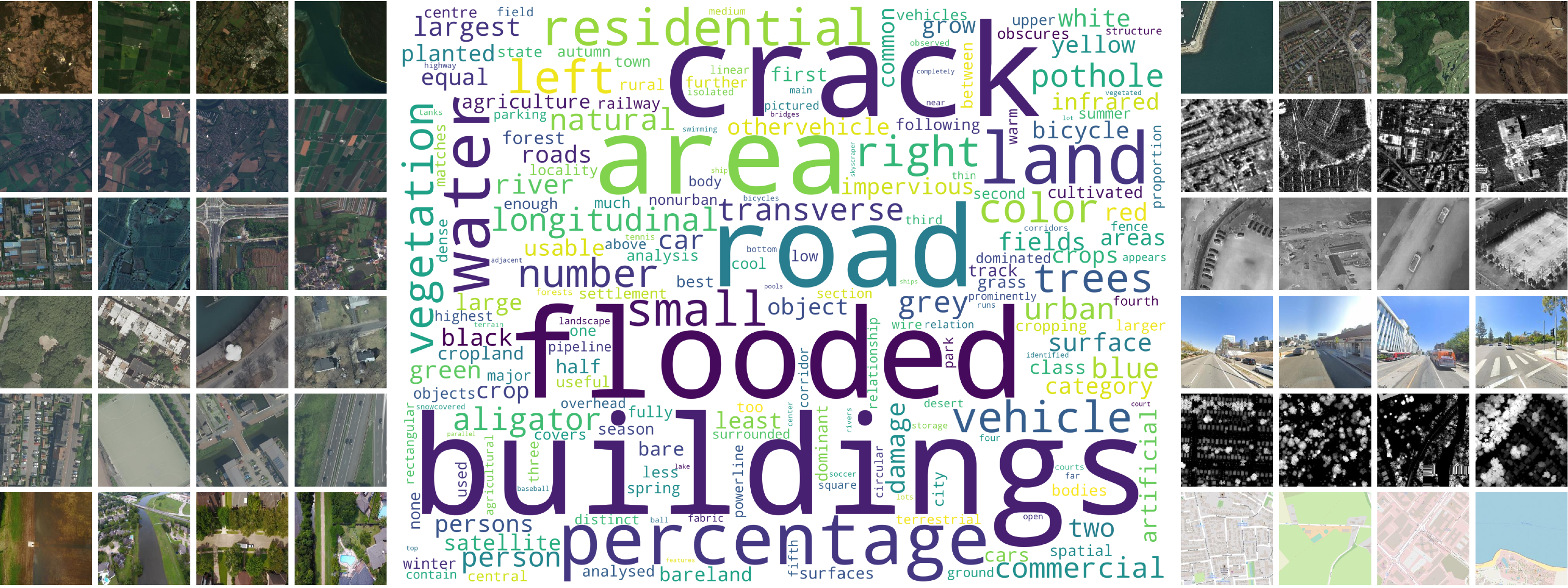}
  \caption{Overview of the proposed EO-Res and EO-Mod benchmark, constructed by integrating multi-resolution and multi-modality remote sensing datasets under a unified image-language understanding setting.}
  \label{fig:data}
\end{figure*}

To systematically investigate model merging in EO,  we construct a benchmark (see Fig.~\ref{fig:data}) that captures two major sources of heterogeneity in EO data: \emph{spatial resolution} and \emph{sensing modality}. Accordingly, the benchmark is organized into two groups. The first group, EO-Res, covers six spatial resolutions ranging from medium-resolution satellite imagery to centimeter-level UAV observations. The second group, EO-Mod, covers six representative EO sensing modalities or data sources, ranging from optical, SAR, and infrared imagery to OSM maps, nDSM, and street-view imagery. All datasets are constructed under a unified EO image-language understanding setting, where each sample consists of an EO observation, a textual input, and a target response. Each dataset is divided into independent training, validation, and test splits to support consistent fine-tuning and evaluation.

\subsubsection{Resolution Set}
EO-Res contains six datasets, namely EO-Res-30, EO-Res-10, EO-Res-0.3, EO-Res-0.15, EO-Res-0.08, and EO-Res-0.01, corresponding to spatial resolutions of 30~m, 10~m, 0.3~m, 0.15~m, 0.08~m, and 0.01~m, respectively.

\textbf{EO-Res-30} is built from Landsat30-AU \cite{ma2026landsat30}, which is based on 30-meter imagery acquired by Landsat 5, 7, 8, and 9 over Australia across more than 36 years. This dataset represents medium-resolution EO understanding and supports diverse forms of scene interpretation and spatial reasoning, including agricultural phenology, cloud and haze interference, dominant land-cover identification, detectability of small structures, large-object presence, numerosity estimation, spatial layout inference, and settlement-scale recognition.

\textbf{EO-Res-10} is derived from the imagery of RSVQA-LR \cite{lobry2020rsvqa}, which is based on Sentinel-2 observations over the Netherlands. The visible bands provide 10-meter resolution imagery with frequent revisit cycles. This dataset captures low-to-medium-resolution EO understanding and includes textual inputs related to object shape, size, relative position, existence, and comparative reasoning across object categories.

\textbf{EO-Res-0.3} is constructed from EarthVQA \cite{wang2024earthvqa}, which uses WorldView-3 imagery collected from 24 urban and rural regions in China. The dataset is geographically balanced across urban and rural scenes. It includes image-text samples involving object-level statistics, semantic and spatial relations, and more comprehensive scene analysis over multiple object categories, such as transportation facilities, water sources around agricultural areas, and land-use patterns.

\textbf{EO-Res-0.15} is built from the imagery of RSVQA-HR \cite{lobry2020rsvqa}, which uses 15~cm aerial RGB orthoimagery from the USGS high resolution orthoimagery collection. The source imagery covers most urban areas of the United States as well as selected areas of interest, with acquisition dates ranging from 2000 to 2016. Similar to EO-Res-10, this dataset emphasizes high-resolution spatial understanding, including object properties, relative position, existence, and comparison.

\textbf{EO-Res-0.08} is derived from HRVQA \cite{li2024hrvqa}, which is based on 8~cm aerial imagery collected from Dutch OpenData. The imagery covers representative Dutch cities, including Utrecht, Rotterdam, Enschede, and Amsterdam. This dataset represents very high resolution aerial scene understanding and includes samples concerning concept presence, cross-category comparison with respect to attributes such as area and quantity, and the attributes of specific objects.

\textbf{EO-Res-0.01} is constructed from FloodNet-VQA \cite{rahnemoonfar2021floodnet}, which contains unmanned aerial vehicle (UAV) imagery collected by DJI Mavic Pro platforms after Hurricane Harvey in Texas. This dataset represents a near-ground EO setting with extremely high spatial detail and disaster-related scene content. It includes image-text samples involving object counting, attribute-conditioned counting, and image-level condition recognition, such as road condition and overall flood status.

\lia{\noindent\textbf{Summary.}
EO-Res mainly evaluates scale-aware EO reasoning. Lower-resolution subsets emphasize coarse land-cover recognition, scene-level interpretation, and large-scale spatial reasoning, while higher-resolution subsets focus on object existence, counting, attributes, spatial relations, and fine-grained comparison. The UAV-resolution subset further examines near-ground disaster-related reasoning, such as flood-condition recognition and attribute-conditioned object counting.}

\subsubsection{Modality Set} EO-Mod contains six datasets, namely EO-Mod-OPT, EO-Mod-SAR, EO-Mod-IR, EO-Mod-SVI, EO-Mod-nDSM, and EO-Mod-OSM, corresponding to optical imagery, SAR imagery, infrared imagery, street-view imagery, nDSM, and OSM representations, respectively. Compared with EO-Res, which emphasizes variation in observation scale, EO-Mod focuses on heterogeneity in sensing physics, image formation, semantic abstraction, and representation structure.

\textbf{EO-Mod-OPT} is derived from VRSBench \cite{li2024vrsbench}, whose imagery is collected from the DOTA-v2 \cite{ding2021object} and DIOR \cite{li2020object} datasets. This dataset represents optical remote sensing and includes diverse scene elements and object categories. The associated textual inputs cover object attributes such as category, color, position, and size, as well as scene characteristics and more complex reasoning over visible objects and their relationships.

\textbf{EO-Mod-SAR} is built from SARLang-1M \cite{wei2026sarlang}, which contains SAR imagery from more than 59 cities worldwide. The dataset integrates imagery from four different sources and over 12 satellites, covering representative SAR scenes such as airports, harbors, rivers, schools, residential areas, forests, and commercial zones. This supports image-language understanding over object identity, category, count, region-level references, positioning, and general scene interpretation from SAR imagery.

\textbf{EO-Mod-IR} is constructed from HIT-UAV \cite{suo2023hit}, a high-altitude infrared thermal dataset collected by UAVs in scenes such as schools, parking lots, roads, and playgrounds. Based on these thermal observations and annotations of categories (i.e.,  person, car, bicycle, and other vehicles) that frequently appear in search-and-rescue scenarios, we construct textual inputs focusing on object existence, counting, and category-level comparison.

\textbf{\lia{EO-Mod-SVI}} uses street-view imagery from RDD2022 \cite{arya2024rdd2022} collected in the United States, including locations in California, Massachusetts, and New York. The source dataset focuses on road damage detection, with annotated categories including longitudinal cracks, transverse cracks, alligator cracks, and potholes. We convert these annotations into an image-language understanding setting involving damage existence, quantity estimation, and comparison based on the most dominant damage type.

\textbf{EO-Mod-nDSM} is derived from GAMUS \cite{xiong2023gamus}, where nDSMs are generated from LiDAR point clouds over five cities: Oklahoma, Washington, D.C., Philadelphia, Jacksonville, and New York City. The source data are annotated at the pixel level with six land-cover categories: ground, low vegetation, building, water, road, and tree. Since building and tree structures are visually salient in nDSM representations, we construct textual inputs that focus on estimating their relative proportions within each scene.

\textbf{EO-Mod-OSM} is constructed from OpenMapCD \cite{chen2024objformer}, which contains OSM representations from 40 regions at zoom level 18. The source data cover seven common land-cover categories, including bareland, cropland, vegetation, water, road, building, and other developed spaces. Based on these map-based representations, we build textual inputs concerning category existence, spatial position, dominance comparison, thresholded area proportion, and broad scene characterization in terms of natural versus human-made regions.

\lia{\noindent\textbf{Summary.}
EO-Mod mainly evaluates modality-aware EO reasoning across different sensing mechanisms and representation forms. It covers visible-object reasoning in optical imagery, semantic and spatial interpretation in SAR imagery, thermal object reasoning in infrared imagery, road-damage understanding in street-view imagery, structural proportion estimation in nDSM data, and land-cover/layout reasoning in OSM maps.}

\subsection{Data Statistics}

Table~\ref{tab:data_stats} summarizes the statistics of the proposed benchmark. In total, the benchmark contains 12 datasets, including six datasets in EO-Res and six datasets in EO-Mod. For 11 datasets, we construct 9,000 training samples, 1,000 validation samples, and 1,000 test samples. The only exception is EO-Res-0.01, which contains 2,500 training samples, 1,000 validation samples, and 1,000 test samples. \lia{This subset consists of centimeter-level UAV images with substantially larger image sizes and richer fine-grained details, making both training and evaluation significantly more time-consuming. We therefore use 2,500 training samples as a practical trade-off between computational feasibility and data coverage. Since all merging methods use the same EO-Res-0.01 setting and are evaluated on the same test set, this difference does not introduce a method-specific bias.}

From the perspective of spatial scale, EO-Res spans six resolution levels from 30~m to 0.01~m, covering more than three orders of magnitude in observation scale. When it comes to sensing modality, EO-Mod covers optical imagery, SAR imagery, infrared imagery, street-view imagery, nDSM products, and OSM maps, thereby including both image-based observations and structured geospatial representations.

Overall, the benchmark is designed to be diverse in both scale and modality while remaining largely balanced in split configuration. This property is particularly desirable for model merging, as it allows us to study whether adapters trained on heterogeneous EO datasets encode complementary or conflicting knowledge under a controlled evaluation protocol.

\begin{table*}[t]
\centering
\caption{Statistics of the proposed EO benchmark for model merging.}
\label{tab:data_stats}
\setlength{\tabcolsep}{6pt}
\begin{tabular}{lllc ccc}
\toprule
Dataset & Group & Source & Resolution / Modality & Train & Val & Test \\
\midrule
EO-Res-30   & \multirow{6}{*}{Resolution} & Landsat30-AU & 30 m        & 9,000 & 1,000 & 1,000 \\
EO-Res-10   &                             & RSVQA-LR     & 10 m        & 9,000 & 1,000 & 1,000 \\
EO-Res-0.3  &                             & EarthVQA     & 0.3 m       & 9,000 & 1,000 & 1,000 \\
EO-Res-0.15 &                             & RSVQA-HR     & 0.15 m      & 9,000 & 1,000 & 1,000 \\
EO-Res-0.08 &                             & HRVQA        & 0.08 m      & 9,000 & 1,000 & 1,000 \\
EO-Res-0.01 &                             & FloodNet-VQA     & 0.01 m      & 2,500 & 1,000 & 1,000 \\
\midrule
EO-Mod-OPT & \multirow{6}{*}{Modality} & VRSBench   & Optical      & 9,000 & 1,000 & 1,000 \\
EO-Mod-SAR     &                         & SARLang-1M & SAR          & 9,000 & 1,000 & 1,000 \\
EO-Mod-IR      &                         & HIT-UAV    & Infrared     & 9,000 & 1,000 & 1,000 \\
EO-Mod-SVI     &                         & RDD2022    & Street-view  & 9,000 & 1,000 & 1,000 \\
EO-Mod-nDSM    &                         & GAMUS      & nDSM         & 9,000 & 1,000 & 1,000 \\
EO-Mod-OSM     &                         & OpenMapCD  & OSM          & 9,000 & 1,000 & 1,000 \\
\bottomrule
\end{tabular}
\end{table*}

\subsection{Models}

\lia{To obtain task-specific expert models for subsequent merging, we adopt parameter-efficient fine-tuning based on LoRA. All experiments use Qwen3-VL-2B-Instruct and Qwen3-VL-4B-Instruct~\cite{bai2025qwen3} as the base MLLMs. We select the Qwen-VL family because it is a representative open-source MLLM family with strong general vision-language capabilities, multiple publicly available model scales, and strong performance reported in recent EO benchmarks~\cite{an2026choice}. This choice is also consistent with recent RS-MLLM studies, where the Qwen-VL family has been adopted as the initialization backbone in works such as Geo-R1~\cite{zhang2026geo}, RS-EOT~\cite{shao2025asking}, and ZoomEarth~\cite{liu2025zoomearth}. These properties make Qwen-VL suitable for reproducible and scale-aware evaluation. Specifically, Qwen3-VL-2B enables efficient evaluation across diverse datasets and merging methods, while Qwen3-VL-4B provides a larger backbone for validating whether the observed trends persist under backbone scaling. Using two scales from the same MLLM family also allows us to study backbone scaling while keeping the vision-language architecture, tokenizer, multimodal interface, and training recipe largely controlled, which is important because our objective is parameter-space merging rather than benchmarking heterogeneous MLLM architectures. For each dataset, we independently fine-tune one LoRA adapter on top of the common backbone, resulting in 12 task-specific adapters for each base MLLM.}

During fine-tuning, the pretrained backbone parameters are frozen, and only the LoRA parameters are updated. We apply LoRA to attention projection layers, including \texttt{q\_proj}, \texttt{k\_proj}, \texttt{v\_proj}, and \texttt{o\_proj}. The LoRA rank is set to $r=16$ with a scaling factor of $\alpha=32$, and the LoRA dropout is 0.1. This configuration yields lightweight task-specific adaptations while preserving a shared base model for all experiments.

All adapters are trained under a unified optimization setup to ensure fair comparison across datasets. Specifically, we use the AdamW optimizer \cite{loshchilov2017decoupled} with a learning rate of $1\times10^{-4}$, weight decay of 0.01, cosine learning-rate scheduling, warmup ratio of 0.03, and gradient clipping with a maximum gradient norm of 1.0. Training is conducted in bfloat16 precision on 2 NVIDIA RTX 5880 Ada Generation GPUs with DeepSpeed ZeRO-2. The per-device batch size is 4, and gradient accumulation is set to 4, corresponding to an effective global batch size of 32. Instead of fixing the number of epochs, we use a fixed training budget of 1,000 optimization steps for each dataset, and checkpoints are saved every 200 steps. The resulting 12 independently fine-tuned LoRA adapters serve as the expert models that are subsequently merged by different model merging methods.

\section{Experiment}

\subsection{Model Merging Methods}

We evaluate a diverse set of model merging methods for EO MLLMs, including both general-purpose task-vector baselines and recent approaches tailored to mitigate interference in low-rank adaptation settings. Specifically, our benchmark includes TA, TIES, DARE-TIES, TSV, Iso-C, and RobustMerge. In addition, we also evaluate Iso-C as a post-processing step combined with several base methods, namely TIES+Iso-C, DARE-TIES+Iso-C, and TSV+Iso-C. Since existing studies \cite{stoica2024model,panariello2025accurate} show that LoRA-adapted models are more difficult to merge directly than fully fine-tuned models, we further compare different merging spaces for low-rank updates, following the protocol in \cite{panariello2025accurate}. 

We evaluate three merging spaces: Full Space, KnOTS Space, and Core Space. Full Space reconstructs LoRA updates into full-size weight matrices and performs merging directly in the original parameter space. KnOTS Space aligns LoRA updates in a shared subspace derived from singular value decomposition (SVD), thereby improving compatibility across adapters. Core Space further operates in a compact low-rank representation built from shared reference bases, which improves both alignment quality and computational efficiency for LoRA merging.

We briefly summarize the evaluated methods as follows. TA linearly combines task-specific updates as task vectors. TIES trims low-magnitude parameters and resolves sign conflicts among task vectors, while DARE-TIES further introduces parameter dropping and rescaling before conflict-aware merging. TSV reduces interference by exploiting singular vectors of task updates. Iso-C applies isotropic correction to the merged update and can be used either alone or as a post-processing step on top of other merging methods. Finally, RobustMerge is a parameter-efficient merging method designed for LoRA-based MLLMs, which improves low-rank merging by promoting direction robustness through parameter pruning and scaling.

As a linear baseline, TA is evaluated in Full Space. For TIES, DARE-TIES, TSV, Iso-C, and their Iso-C-enhanced variants, we report results in all three spaces, i.e., Full, KnOTS, and Core. For RobustMerge, we report results in Full Space, since its formulation directly operates on LoRA modules rather than the KnOTS/Core projection pipeline.  For clarity, we denote each evaluated configuration by its base method name in Full Space, and by the convention \textit{Space-Method} in the other two spaces; for example, TIES, KnOTS-TIES, and Core-TIES.

To select hyperparameters for each method, we adopt the widely used validation holdout strategy \cite{stoica2024model, marczak2025no, gargiulo2025task}, in which model selection is performed on the validation split and the best hyperparameter configuration is then applied to the test set. This strategy is substantially more practical than repeated retraining-based alternatives for deep networks, where more expensive validation schemes can become prohibitive. Following prior work, we perform a linear search over hyperparameters, starting from a predefined minimum value and increasing it with fixed increments until validation performance no longer improves. The search space is defined as follows. The scaling factor $\alpha$ is searched for all methods, starting from 0.1 and increasing in increments of 0.1. For TIES and DARE-TIES, the top-$K$ parameter is searched starting from 10 with increments of 10. For DARE-TIES, the pruning factor $p$ is searched starting from 0.1 with increments of 0.1. For RobustMerge, we search the pruning rate, starting from 0.1 and increasing in increments of 0.1. The resulting best validation configuration is then used for final evaluation on the test set.

\subsection{Evaluation Protocol}

We adopt an independent task evaluation protocol, in which each model is evaluated separately on the test split of every dataset. Concretely, although our benchmark is formulated as EO image-language understanding, the underlying task format is a multiple-choice visual question answering setting. For each sample, the model is given an EO observation together with a textual query and a set of candidate responses, and is required to select the correct answer.

As the primary evaluation metric, we use multiple-choice accuracy, i.e., the percentage of correctly answered test samples. For each method, we report the accuracy on all 12 datasets individually. In addition, to summarize performance at the group level, we report the average accuracy over EO-Res and the average accuracy over EO-Mod. This allows us to evaluate not only per-task behavior but also overall robustness under cross-resolution and cross-modality heterogeneity.

\lia{We compare three categories of models. First, we evaluate the base model in the zero-shot setting, i.e., Qwen3-VL-2B and Qwen3-VL-4B without EO-specific adaptation. This serves as the foundation-model reference. Second, we evaluate the single-task fine-tuned models, namely the 12 LoRA adapters trained independently on each benchmark dataset for each base MLLM. These models provide an approximate upper reference for task-specific performance, since each of them is specialized to one individual EO setting. This setting also serves as a known-subset expert-selection reference. For each test subset, the corresponding specialized adapter is evaluated according to its subset identity, such as spatial resolution in EO-Res or sensing modality in EO-Mod. It preserves expert specialization, but requires retaining all specialized adapters and assumes access to the correct subset identity at inference time. Third, we evaluate the merged models obtained by combining multiple LoRA adapters using different merging methods and merging spaces. Unlike expert selection or routing-based integration, the merged model is a single unified model and does not require inference-time adapter selection.}

This evaluation protocol enables us to assess model merging from two complementary perspectives. On the one hand, comparing merged models against the zero-shot base model quantifies whether merging successfully transfers EO-specific knowledge into the base model. On the other hand, comparing merged models against the independently fine-tuned models reveals the performance gap between unified deployment and fully specialized experts.

\begin{table*}[t]
\centering
\caption{Accuracy (\%) of different merging methods on the Resolution Set. We report performance on each dataset together with the average accuracy over the six EO-Res datasets. Columns 30 m, 10 m, 0.3 m, 0.15 m, 0.08 m, and 0.01 m denote EO imagery at the corresponding spatial resolutions. \lia{The base MLLM is Qwen3-VL-2B-Instruct.}}
\label{tab:res_results}
\setlength{\tabcolsep}{5pt}
\begin{tabular}{lccccccc}
\toprule
\textbf{Method} & \textbf{30 m} & \textbf{10 m} & \textbf{0.3 m} & \textbf{0.15 m} & \textbf{0.08 m} & \textbf{0.01 m} & \textbf{Avg.} \\
\midrule
Zero-shot  & 54.8 & 77.7 & 62.7 & 70.6 & 44.2 & 64.2 & 62.4 \\
Individual  & 88.4 & 90.2 & 86.8 & 92.8 & 85.4 & 88.2 & 88.6 \\
\midrule
TA  & 42.8 & 36.9 & 55.2 & 58.5 & 37.7 & 59.3 & 48.4 \\
TIES  & 76.6 & 72.4 & 84.0 & 78.4 & 43.8 & 82.7 & 73.0 \\
KnOTS-TIES & 66.4 & 70.8 & 84.5 & 73.5 & 47.1 & 62.8 &  67.5 \\
Core-TIES  & 80.3 & 71.2 & 84.8 & 80.1 & 44.9 & 84.1 & 74.2 \\
DARE-TIES  & 79.5 & 73.7 & 83.0 & 78.7 & 47.8 & 83.2 & 74.3 \\
KnOTS-DARE-TIES & 81.2 & 71.0 & 84.6 & 79.4 & 49.2 & 84.4 & 75.0 \\
Core-DARE-TIES  & 81.7 & 72.5 & 83.5 & 81.4 & 45.4 & 84.4 & 74.8 \\
TSV  & 80.1 & 72.6 & 84.2 & 81.2 & 52.4 & 83.8 & 75.7 \\
KnOTS-TSV & 44.1 & 36.4 & 52.5 & 59.3 & 36.6 & 59.1 & 48.0 \\
\textbf{Core-TSV}  & \textbf{85.9} & \textbf{75.7} & \textbf{81.7} & \textbf{84.2} & \textbf{60.0} & \textbf{84.5} & \textbf{78.7} \\
TIES+Iso-C  & 36.0 & 62.8 & 63.8 & 62.3 & 31.8 & 54.9 & 51.9 \\
KnOTS-TIES+Iso-C & 38.9 & 36.0 & 51.2 & 58.5 & 34.1 & 51.1 & 45.0 \\
Core-TIES+Iso-C  & 41.7 & 36.4 & 52.7 & 59.5 & 36.9 & 57.7 & 47.5 \\
DARE-TIES+Iso-C  & 74.4 & 72.3 & 84.2 & 77.7 & 42.8 & 83.4 & 72.5 \\
KnOTS-DARE-TIES+Iso-C & 50.8 & 65.8 & 66.8 & 63.3 & 35.9 & 52.4 & 55.8 \\
Core-DARE-TIES+Iso-C  & 41.8 & 36.2 & 52.4 & 58.9 & 36.2 & 56.6 & 47.0 \\
TSV+Iso-C  & 68.3 & 70.5 & 84.6 & 76.0 & 41.3 & 71.2 & 68.7 \\
KnOTS-TSV+Iso-C & 43.7 & 36.0 & 56.4 & 59.5 & 37.1 & 59.6 & 48.7 \\
Core-TSV+Iso-C & 75.2 & 71.8 & 84.5 & 76.7 & 40.8 & 67.7 & 69.5 \\
Iso-C  & 43.2 & 37.5 & 56.2 & 58.7 & 38.1 & 59.3 & 48.8 \\
KnOTS-Iso-C & 44.2 & 36.6 & 55.4 & 58.8 & 37.3 & 59.1 & 48.6 \\
Core-Iso-C  & 42.8 & 37.8 & 54.5 & 58.6 & 37.4 & 59.5 & 48.4 \\
RobustMerge  & 43.4 & 37.3 & 55.3 & 59.0 & 37.6 & 60.3 & 48.8 \\
\bottomrule
\end{tabular}
\end{table*}

\begin{table*}[t]
\centering
\caption{\lia{Accuracy (\%) of different merging methods on the Resolution Set. We report performance on each dataset together with the average accuracy over the six EO-Res datasets. Columns 30 m, 10 m, 0.3 m, 0.15 m, 0.08 m, and 0.01 m denote EO imagery at the corresponding spatial resolutions. The base MLLM is  Qwen3-VL-4B-Instruct. }}
\label{tab:res_results2}
\setlength{\tabcolsep}{5pt}
\begin{tabular}{lccccccc}
\toprule
\textbf{Method} & \textbf{30 m} & \textbf{10 m} & \textbf{0.3 m} & \textbf{0.15 m} & \textbf{0.08 m} & \textbf{0.01 m} & \textbf{Avg.} \\
\midrule
Zero-shot  & 54.7 & 68.6 & 79.5 & 72.6 & 38.7 & 79.8 & 65.7 \\
Individual  & 89.4 & 92.9 & 86.2 & 93.2 & 86.1 & 90.7 & 89.8 \\
\midrule
TA  & 57.4 & 64.5 & 78.2 & 71.0 & 30.0 & 71.6 & 62.1 \\
TIES  & 70.5 & 58.4 & 78.5 & 83.3 & 44.0 & 86.8 & 70.3 \\
KnOTS-TIES & 78.4 & 77.9 & 80.4 & 80.6 & 42.2 & 88.4 & 74.6 \\
Core-TIES  & 82.0 & 81.4 & 78.9 & 83.6 & 46.8 & 88.1 & 76.8 \\
DARE-TIES  & 89.4 & 78.5 & 78.3 & 85.5 & 47.9 & 87.6 & 76.4 \\
KnOTS-DARE-TIES & 81.5 & 79.3 & 79.7 & 83.8 & 45.0 & 87.7 & 76.2 \\
Core-DARE-TIES  & 82.7 & 80.7 & 79.0 & 83.5 & 53.3 & 87.9 & 77.9 \\
TSV  & 81.0 & 83.4 & 75.9 & 86.6 & 56.2 & 87.5 & 78.4 \\
KnOTS-TSV & 47.5 & 67.4 & 77.0 & 73.5 & 38.7 & 75.3 & 63.2 \\
\textbf{Core-TSV}  & \textbf{84.1} & \textbf{75.7} & \textbf{74.7} & \textbf{89.3} & \textbf{66.2} & \textbf{88.1} & \textbf{81.1} \\
TIES+Iso-C  & 77.7 & 77.8 & 79.7 & 80.0 & 41.3 & 88.4 & 74.1 \\
KnOTS-TIES+Iso-C & 46.4 & 62.2 & 77.0 & 71.7 & 30.7 & 74.0 & 60.4 \\
Core-TIES+Iso-C  & 46.5 & 63.6 & 72.8 & 69.9 & 30.7 & 71.8 & 59.2 \\
DARE-TIES+Iso-C  & 78.2 & 79.4 & 78.4 & 81.9 & 42.9 & 88.3 & 74.9 \\
KnOTS-DARE-TIES+Iso-C & 78.0 & 74.8 & 81.0 & 80.8 & 41.7 & 88.9 & 74.2 \\
Core-DARE-TIES+Iso-C  & 45.3 & 63.9 & 73.2 & 70.7& 30.4 & 72.9 & 59.4 \\
TSV+Iso-C  & 78.3 & 79.6 & 79.9 & 80.3 & 41.9 & 88.2 & 74.7 \\
KnOTS-TSV+Iso-C & 57.8 & 63.9 & 77.4 & 70.9 & 30.7 & 71.2 & 62.0 \\
Core-TSV+Iso-C & 82.7 & 79.3 & 80.1 & 81.3 & 42.1 & 88.3 & 75.6 \\
Iso-C  & 58.0 & 64.1 & 78.2 & 70.6 & 29.6 & 70.9 & 61.9 \\
KnOTS-Iso-C & 57.6 & 64.3 & 78.3 & 70.9 & 29.3 & 70.2 & 61.8 \\
Core-Iso-C  & 57.9 & 64.0 & 77.1 & 70.5 & 29.3 & 71.1 & 61.7 \\
RobustMerge  & 59.0 & 63.5 & 78.6 & 70.8 & 29.4 & 70.9 & 62.0 \\
\bottomrule
\end{tabular}
\end{table*}

\begin{figure}[!t]
  \centering
  \includegraphics[width=0.5\textwidth]{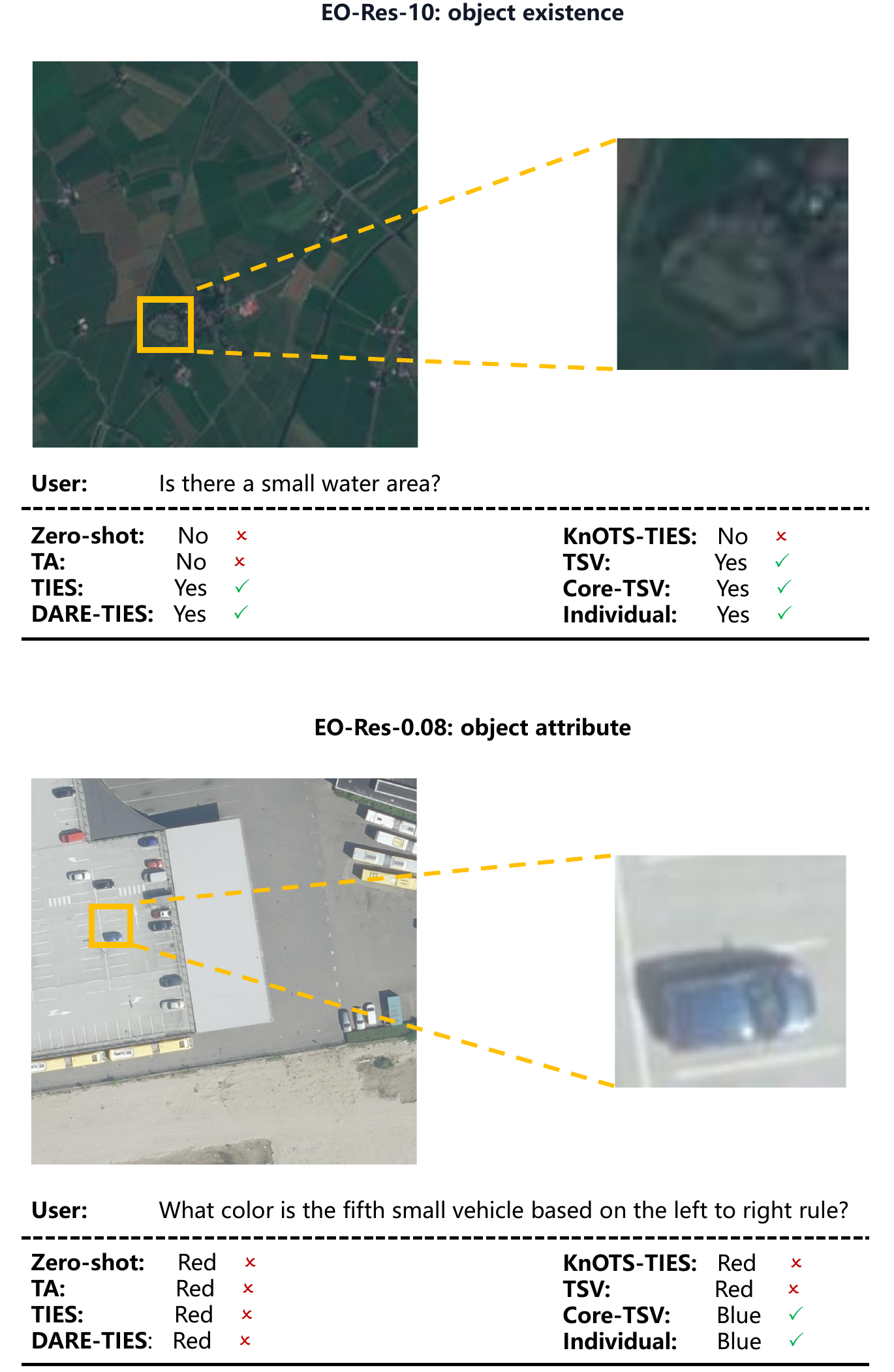}
  \caption{Qualitative examples on the EO-Res dataset. We compare the zero-shot base model, different model merging strategies, and the corresponding single-task expert. The examples cover resolution variation, including medium-resolution water presence and fine-grained high-resolution attribute recognition.}
  \label{fig:res}
\end{figure}

\begin{table*}[t]
\centering
\caption{Accuracy (\%) of different merging methods on the Modality Set. We report performance on each dataset together with the average accuracy over the six EO-Mod datasets. Columns OPT, SAR, IR, SVI, nDSM, and OSM denote optical imagery, synthetic aperture radar imagery, infrared imagery, street-view imagery, normalized digital surface models, and OpenStreetMap representations, respectively. \lia{The base MLLM is Qwen3-VL-2B-Instruct.}}
\label{tab:sens_results}
\setlength{\tabcolsep}{5pt}
\begin{tabular}{lccccccc}
\toprule
\textbf{Method} & \textbf{OPT} & \textbf{SAR} & \textbf{IR} & \textbf{SVI} & \textbf{nDSM} & \textbf{OSM} & \textbf{Avg.} \\
\midrule
Zero-shot & 54.6 & 59.0 & 52.3 & 35.1 & 25.5 & 56.0 & 47.1 \\
Individual & 83.5 & 83.4 & 93.6 & 81.7 & 71.8 & 85.7 & 83.3 \\
\midrule
TA & 31.9 & 18.4 & 37.0 & 37.6 & 6.7 & 39.0  &  28.4 \\
TIES  & 71.9 & 46.0 & 66.3 & 58.3 & 34.3 & 67.7 & 57.4 \\
KnOTS-TIES & 65.8 & 45.3 & 62.6 & 54.2 & 24.6 & 66.6 & 53.2  \\
Core-TIES  & 74.4 & 50.0 & 68.6 & 60.4 & 36.4 & 71.2 & 60.2 \\
DARE-TIES  & 75.6 & 47.3 & 69.4 & 60.1 & 38.9 & 69.7 & 60.2 \\
KnOTS-DARE-TIES & 74.0 & 46.2 & 65.8 & 59.9 & 28.3 & 69.9 & 57.4 \\
Core-DARE-TIES  & 76.2 & 48.4 & 70.3 & 65.0& 41.4 & 73.9 & 62.5 \\
TSV  & 75.8 & 58.0 & 75.1 & 56.9 & 42.5 & 70.9 & 63.2 \\
KnOTS-TSV & 32.1 & 16.7 & 28.6 & 17.2 & 2.1 & 36.5 & 22.2 \\
\textbf{Core-TSV}  & \textbf{78.3} & \textbf{58.1} & \textbf{80.1} & \textbf{66.9} & \textbf{51.0} & \textbf{77.8} & \textbf{68.7} \\
TIES+Iso-C  & 36.6 & 46.5 & 59.9 & 50.1 & 22.0 & 55.3 & 45.1 \\
KnOTS-TIES+Iso-C & 33.0 & 17.3 & 29.5 & 38.8 & 2.7 & 37.0 & 26.4 \\
Core-TIES+Iso-C  & 33.6 & 17.3 & 33.1 & 38.0 & 6.0 & 39.2 & 27.9\\
DARE-TIES+Iso-C  & 71.2 & 45.7 & 64.4 & 58.7 & 33.6 & 66.8 & 56.7 \\
KnOTS-DARE-TIES+Iso-C & 48.7 & 48.2 & 63.2 & 54.6 & 20.4 & 62.3 & 49.6 \\
Core-DARE-TIES+Iso-C  & 33.1 & 18.7 & 33.7 & 38.3 & 5.3 & 40.1 & 28.2 \\
TSV+Iso-C  & 63.9 & 48.4 & 63.4 & 52.3 & 26.5 & 66.3 & 53.5 \\
KnOTS-TSV+Iso-C & 32.0 & 17.8 & 36.9 & 38.1 & 2.3 & 40.5 & 27.9 \\
Core-TSV+Iso-C  & 63.5 & 50.6 & 65.3 & 59.4 & 29.7 & 68.1 & 56.1 \\
Iso-C  & 32.9 & 19.8 & 36.8 & 38.0 & 7.1 & 40.9 & 29.3 \\
KnOTS-Iso-C  & 32.4 & 19.3 & 38.0 & 37.9 & 2.4 & 40.5 & 28.4 \\
Core-Iso-C  & 31.4 & 18.6 & 37.4 & 38.6 & 6.8 & 40.0 & 28.8 \\
RobustMerge & 32.9 & 19.5 & 38.6 & 38.8 & 7.6 & 39.9 & 29.6 \\
\bottomrule
\end{tabular}
\end{table*}

\begin{table*}[t]
\centering
\caption{\lia{Accuracy (\%) of different merging methods on the Modality Set. We report performance on each dataset together with the average accuracy over the six EO-Mod datasets. Columns OPT, SAR, IR, SVI, nDSM, and OSM denote optical imagery, synthetic aperture radar imagery, infrared imagery, street-view imagery, normalized digital surface models, and OpenStreetMap representations, respectively. The base MLLM is  Qwen3-VL-4B-Instruct. }}
\label{tab:sens_results2}
\setlength{\tabcolsep}{5pt}
\begin{tabular}{lccccccc}
\toprule
\textbf{Method} & \textbf{OPT} & \textbf{SAR} & \textbf{IR} & \textbf{SVI} & \textbf{nDSM} & \textbf{OSM} & \textbf{Avg.} \\
\midrule
Zero-shot & 35.0 & 34.2 & 59.9 & 47.9 & 23.5 & 67.0 & 44.6 \\
Individual & 86.3 & 85.9 & 94.4 & 82.4 & 86.9 & 86.6 & 87.1 \\
\midrule
TA & 45.5 & 32.3 & 56.7 & 46.3 & 17.5 & 55.8  &  42.4 \\
TIES  & 66.5 & 35.9 & 79.8 & 60.2 & 26.0 & 74.8 & 57.2 \\
KnOTS-TIES & 77.8 & 44.8 & 73.6 & 61.8 & 54.7 & 75.2 & 64.6  \\
Core-TIES  & 77.2 & 50.9 & 78.9 & 66.0 & 55.7 & 77.1 & 67.6 \\
DARE-TIES  & 72.0 & 50.3 & 80.4 & 63.3 & 55.1 & 76.6 & 66.3 \\
KnOTS-DARE-TIES & 78.3 & 51.2 & 79.0 & 64.9 & 55.5 & 76.0 & 67.5 \\
Core-DARE-TIES  & 80.4 & 56.4 & 82.1 & 62.9 & 60.8 & 76.7 & 69.9 \\
TSV  & 79.8 & 58.6 & 81.8 & 62.8 & 55.9 & 78.3 & 69.5 \\
KnOTS-TSV & 64.7 & 40.5 & 70.0 & 60.2 & 43.4 & 61.7 & 56.7 \\
\textbf{Core-TSV}  & \textbf{82.9} & \textbf{62.5} & \textbf{83.2} & \textbf{68.5} & \textbf{63.6} & \textbf{81.6} & \textbf{73.7} \\
TIES+Iso-C  & 77.3 & 42.0 & 75.2 & 63.9 & 53.5 & 75.5 & 64.6 \\
KnOTS-TIES+Iso-C & 41.4 & 33.8 & 59.8 & 44.2 & 14.9 & 59.5 & 42.3 \\
Core-TIES+Iso-C  & 38.6 & 33.7 & 58.8 & 44.3 & 15.9 & 57.3 & 41.4\\
DARE-TIES+Iso-C  & 74.8 & 39.4 & 78.3 & 64.9 & 28.4 & 74.8 & 60.1 \\
KnOTS-DARE-TIES+Iso-C & 77.9 & 45.7 & 73.0 & 64.6 & 53.2 & 75.0 & 64.9 \\
Core-DARE-TIES+Iso-C  & 36.5 & 32.1 & 57.8 & 44.7 & 13.5 & 56.4 & 40.2 \\
TSV+Iso-C  & 75.7 & 36.5 & 76.9 & 65.7 & 21.6 & 74.6 & 58.5 \\
KnOTS-TSV+Iso-C & 45.4 & 32.1 & 56.7 & 47.1 & 17.9 & 56.1 & 42.6 \\
Core-TSV+Iso-C  & 78.3 & 48.9 & 78.7 & 69.7 & 47.3 & 76.8 & 66.6 \\
Iso-C  & 47.3 & 31.8 & 56.7 & 47.0 & 17.0 & 56.8 & 42.8 \\
KnOTS-Iso-C  & 46.3 & 32.0 & 57.3 & 47.1 &16.70 & 56.3 & 42.6 \\
Core-Iso-C  & 43.5 & 32.5 & 57.5 & 46.9 & 16.9 & 55.5 & 42.1 \\
RobustMerge & 47.5 & 31.7 & 57.6 & 47.9 & 17.1 & 56.3 & 43.0 \\
\bottomrule
\end{tabular}
\end{table*}

\subsection{Results}
\lia{We report experimental results from two complementary perspectives: cross-resolution merging and cross-modality merging. Specifically, Table~\ref{tab:res_results} and Table~\ref{tab:res_results2} summarize the performance of different merging methods on EO-Res, while Table~\ref{tab:sens_results} and Table~\ref{tab:sens_results2} present the corresponding results on EO-Mod. In both cases, we compare the zero-shot base model, independently fine-tuned models, and merged models, and report both per-task accuracy and the average accuracy over each benchmark group.}

\subsubsection{Cross-Resolution Merging Results}

\lia{The cross-resolution results on Qwen3-VL-2B and Qwen3-VL-4B show consistent trends. A clear observation is that directly applying linear task-vector merging is insufficient in the cross-resolution setting. On Qwen3-VL-2B, TA yields only 48.4\% average accuracy, which is substantially below the zero-shot base model and markedly worse than stronger LoRA-aware baselines. A similar pattern (62.1\%) is also observed on Qwen3-VL-4B, indicating that naive linear composition of low-rank adapters remains unreliable even when the backbone size increases. This result suggests that scale variation across EO-Res induces incompatible update directions that cannot be resolved by simple task-vector addition.}

\lia{Methods explicitly designed to mitigate task interference provide much stronger results on both backbones. On Qwen3-VL-2B, TIES and DARE-TIES achieve average accuracies of 73.0\% and 74.3\%, respectively. The Qwen3-VL-4B results (70.3\% for TIES and 76.4\% for DARE-TIES) show the same tendency, with conflict-aware merging methods consistently outperforming TA. This confirms that suppressing incompatible updates is important when combining adapters trained at different spatial resolutions. Nevertheless, a clear gap remains between merged models and independently fine-tuned experts on both model scales, indicating that cross-resolution EO merging is feasible but still challenging.}

\lia{Among all evaluated configurations, TSV in Core Space delivers the strongest overall performance on the Resolution Set, reaching an average accuracy of 78.7\% for Qwen3-VL-2B and 81.1\% for Qwen3-VL-4B. It also achieves the best results on most individual datasets. This pattern suggests that singular vector-based merging particularly benefits from being performed in an aligned and compact low-rank space. In cross-resolution EO merging, different adapters may emphasize different levels of visual observability, ranging from coarse land-cover cues at medium resolution to fine-grained object details at centimeter resolution. Core Space helps concentrate the merge on more stable and shared low-rank directions, while TSV preserves dominant singular directions that carry task-relevant updates. This may explain why Core-TSV is more robust than methods that directly merge full low-rank updates.}

\lia{The choice of merging space also plays an important role in both backbones, although its effect is method-dependent. For Qwen3-VL-2B, Core Space improves TIES from 73.0\% in Full Space to 74.2\%, and improves TSV more substantially from 75.7\% to 78.7\%. Similar behavior is observed on Qwen3-VL-4B, where Core Space generally provides more stable results for strong merging operators. By contrast, KnOTS Space is not uniformly beneficial and can severely degrade some methods, such as TSV. This indicates that the usefulness of a merging space depends on how well it matches the underlying merging operator, and this conclusion remains consistent across the two backbone sizes.}

\lia{Methods involving Iso-C do not show consistent advantages on the Resolution Set. Iso-C alone performs poorly across all merging spaces, with average accuracies of only around 48 $\sim$ 49\% for Qwen3-VL-2B and 61 $\sim$ 62\% for Qwen3-VL-4B. Although some Iso-C variants in Full Space achieve competitive performance, they still do not surpass the best non-Iso-C counterparts. RobustMerge also remains limited, attaining 48.8\% on Qwen3-VL-2B and 62.0\% on Qwen3-VL-4B. These results suggest that their underlying assumptions do not adequately match the structure of resolution-induced heterogeneity. In the Resolution Set, the main difficulty is not simply the global scale, isotropy, or directional stability of merged updates. Instead, different spatial resolutions change what information is observable and how visual evidence is represented. The same semantic concept may be clearly visible at one resolution but weakly observable or even absent at another, causing task-specific LoRA updates to contain resolution-specific directions that are poorly aligned with each other. Under such conditions, Iso-C-style correction may fail to remove incompatible directions because it does not explicitly distinguish transferable components from resolution-dependent ones. Similarly, RobustMerge may stabilize certain update directions, but this stabilization can still preserve directions that are only valid for a particular resolution. As a result, these methods may retain or even amplify resolution-specific conflicts rather than isolate the shared knowledge that can be merged reliably.}

Fig.~\ref{fig:res} presents representative qualitative examples from the EO-Res subset. These cases illustrate how resolution variation affects the preservation of EO-specific capabilities after merging. In the medium-resolution example (EO-Res-10), the task requires recognizing a small water area that is only weakly observable in the scene, whereas in the very-high-resolution example the model must identify a fine-grained attribute of a specific vehicle based on spatial ordering. In both cases, the zero-shot base model and the TA baseline fail to provide reliable responses, indicating that neither generic foundation-model knowledge nor naive linear merging is sufficient to handle such scale-dependent visual reasoning. By contrast, Core-TSV produces outputs that are consistent with the corresponding single-task expert, suggesting that stronger merging methods can better preserve both scene-level semantics and fine-grained object-level information across different spatial resolutions.

Overall, the results show that cross-resolution LoRA merging in EO is feasible but remains challenging. The best-performing configurations are those that explicitly exploit low-rank structure and perform merging in a compact aligned space, with Core-TSV emerging as the most effective setup on EO-Res.

\subsubsection{Cross-Modality Merging Results}

\lia{The cross-modality results on both Qwen3-VL-2B and Qwen3-VL-4B are substantially more heterogeneous than the cross-resolution results because the underlying data differ not only in scale but also in sensing physics and representation form. Overall, the cross-modality setting is more challenging for model merging, and the experimental results reveal clearer differences between methods.}

\lia{As in the Resolution Set, TA performs poorly in the Modality Set. On Qwen3-VL-2B, TA achieves only 28.4\% average accuracy, which is far below the zero-shot base model. A similar degradation (42.4\%) is observed on Qwen3-VL-4B, confirming that direct linear addition of LoRA task vectors is insufficient when source adapters are trained on highly heterogeneous EO modalities.}

\lia{Among the stronger baselines, TIES and DARE-TIES provide substantial improvements over TA on both backbones. On Qwen3-VL-2B, their best average accuracies reach 60.2\% and 62.5\%, respectively, both achieved in Core Space. The Qwen3-VL-4B results show the same pattern, with conflict-aware methods consistently serving as stronger baselines than naive task arithmetic. Nevertheless, their performance still falls notably short of independently fine-tuned experts, indicating that modality-level heterogeneity introduces substantial adapter interference.}

\lia{The strongest results are obtained by Core-TSV, which achieves an average accuracy of 68.7\% for Qwen3-VL-2B and 73.7\% for Qwen3-VL-4B, outperforming all other evaluated merging methods by a clear margin. It also delivers the best performance on all six EO-Mod datasets. This consistent superiority suggests that singular vector-based merging in Core Space is particularly effective at preserving complementary information across diverse EO sensing modalities. Since modality-specific adapters may encode highly different visual statistics, such as optical texture, SAR backscatter, thermal contrast, height structure, or map-symbol layouts, directly merging all update directions can introduce severe interference. Core-TSV mitigates this issue by focusing the merge on compact dominant low-rank directions, which are more likely to contain stable task-relevant information than weak, noisy, or modality-specific residual directions.}

\lia{The influence of merging space is even more pronounced in the Modality Set than in the Resolution Set. On Qwen3-VL-2B, Core Space improves TIES from 57.4\% in Full Space to 60.2\%, DARE-TIES from 60.2\% to 62.5\%, and TSV from 63.2\% to 68.7\%. Moreover, for Qwen3-VL-4B, Core Space improves TIES from 57.2\% in Full Space to 67.6\%, DARE-TIES from 66.3\% to 69.9\%, and TSV from 69.5\% to 73.7\%.  By contrast, KnOTS Space can sharply degrade performance for some methods, especially TSV. These results indicate that subspace choice is crucial for cross-modality merging and that not all low-rank alignment strategies transfer equally well to EO.}

\lia{Iso-C-based variants again show mixed or negative effects on the Modality Set. Although some Iso-C variants achieve reasonable performance, they remain clearly below the strongest non-Iso-C counterparts. Iso-C alone performs poorly across all merging spaces, with average accuracies below 30\% for Qwen3-VL-2B and below 43\% for Qwen3-VL-4B. RobustMerge also remains limited, achieving only 29.6\% on Qwen3-VL-2B and 43.0\% on Qwen3-VL-4B. These results indicate that the main challenge in the Modality Set is not merely correcting the overall distribution or improving the directional robustness of merged updates. EO-Mod contains modality-specific representations produced by fundamentally different sensing or encoding mechanisms, including SAR backscatter, infrared thermal responses, nDSM height structures, OSM symbolic maps, and optical imagery. These modalities encode scene information in substantially different ways, which can make their corresponding LoRA updates occupy weakly aligned or even conflicting subspaces. Iso-C-style correction may therefore be ineffective when the dominant issue is the coexistence of incompatible modality-dependent directions rather than global anisotropy alone. Likewise, RobustMerge may preserve directions that appear stable within individual adapters, but such directions are not necessarily transferable across modalities. Without explicitly separating shared semantic updates from modality-specific updates, the merged model can combine conflicting evidence and degrade performance. This explains why Iso-C and RobustMerge perform especially poorly on EO-Mod: they do not sufficiently disentangle the physical or symbolic mechanisms behind different modalities, and thus may amplify modality-specific conflicts instead of preserving transferable knowledge.}

\begin{figure}[!t]
  \centering
  \includegraphics[width=0.38\textwidth]{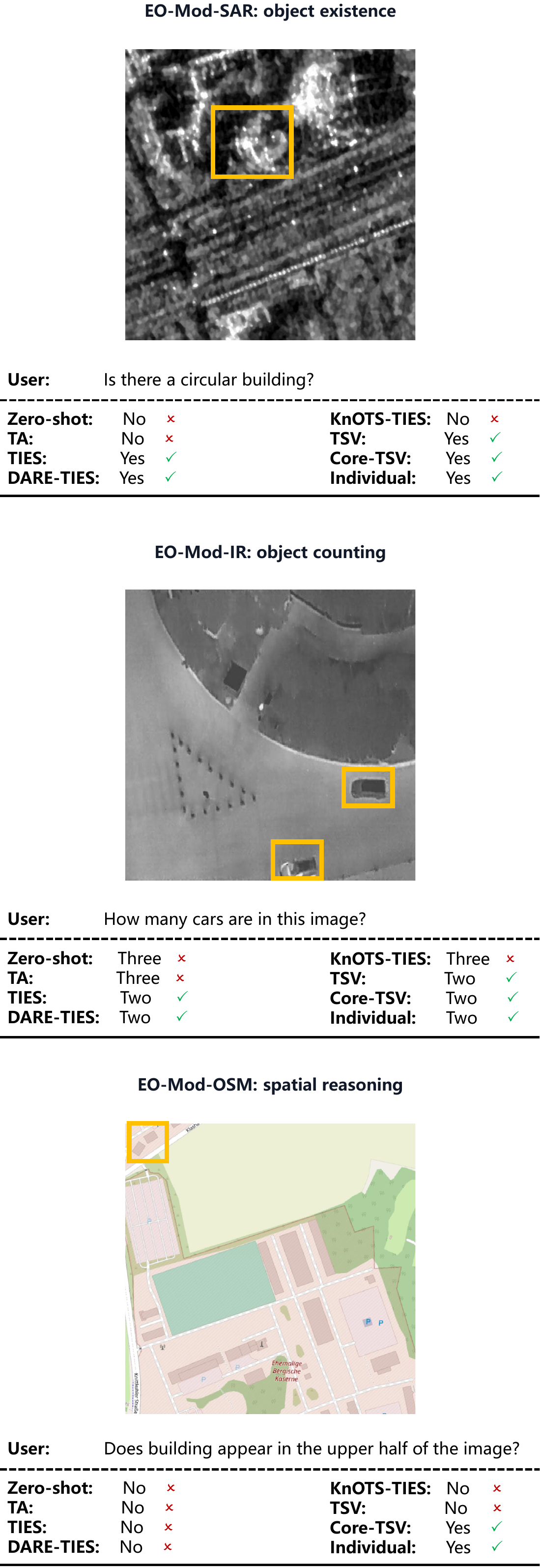}
  \caption{Qualitative examples on the EO-Mod dataset.  We compare the zero-shot base model, different model merging strategies, and the corresponding single-task expert. The examples cover modality heterogeneity, including SAR-based object existence reasoning, infrared vehicle counting, and map-based spatial reasoning.}
  \label{fig:mod}
\end{figure}

Fig.~\ref{fig:mod} shows representative qualitative examples from the EO-Mod subset. These cases highlight the challenge of modality heterogeneity in EO model merging. The SAR case requires the model to infer object existence from radar backscatter patterns, whereas the infrared case focuses on vehicle counting under thermal imaging conditions. The OSM example further evaluates spatial reasoning over a structured map representation. Such tasks differ substantially from standard RGB image understanding and place stronger demands on the merged model’s ability to retain modality-specific knowledge. Consistent with the quantitative results, the zero-shot base model and the TA baseline often fail under these conditions, whereas Core-TSV remains much closer to the single-task expert. This qualitative comparison further supports our conclusion that effective merging requires methods that better preserve modality-specific low-rank adaptations.

Taken together, the cross-modality results are consistent with the cross-resolution findings but more pronounced: merging LoRA adapters across highly heterogeneous EO modalities is possible, yet strongly dependent on both the merging operator and the merging space. Among all tested settings, Core-TSV provides the most robust and consistently superior performance on EO-Mod.

\subsection{Discussion}

The results on EO-Res and EO-Mod reveal several consistent patterns regarding the effects of scale variation, modality heterogeneity, merging method, and merging space on EO model merging.

\subsubsection{Impact of Resolution Variation}
The results on EO-Res show that model merging across spatial scales is feasible, but the performance gap between merged models and single-task experts remains substantial. This suggests that resolution variation introduces a non-trivial form of distribution shift for EO MLLMs. Unlike standard natural image benchmarks, where object appearance changes relatively smoothly, EO imagery at different resolutions can alter the very observability of semantic content. Small objects that are clearly identifiable at 0.08~m or 0.01~m may be barely visible or even absent at 10~m or 30~m. \lia{As a result, LoRA adapters trained at different spatial scales may encode partly incompatible update directions: low-resolution adapters may emphasize scene-level context and land-cover patterns, while high-resolution adapters may focus on object-level attributes, counts, and fine spatial relations. This scale-dependent mismatch explains why naive linear merging performs poorly in our cross-resolution setting.}

\subsubsection{Impact of Modality Heterogeneity}
EO-Mod is consistently more challenging than EO-Res, indicating that modality heterogeneity is an even stronger source of interference than scale variation. This is expected, since the six EO-Mod subsets differ not only in appearance but also in sensing physics and representation form. Optical, SAR, and infrared imagery are produced by fundamentally different imaging mechanisms, while nDSM and OSM further depart from image-based observations by introducing geometric or symbolic structure. Consequently, adapters trained on these datasets are likely to capture more divergent task-specific knowledge than those trained on different spatial resolutions of the same broad EO domain. This observation is also reflected quantitatively in the results: even the best-performing configuration achieves clearly lower average accuracy on EO-Mod than on EO-Res. Taken together, these findings suggest that variation in modality is more disruptive than variation in scale, and that stronger merging strategies are needed to obtain stable cross-modality performance.

\subsubsection{Role of Merging Methods}
Beyond dataset heterogeneity, the choice of merging method itself has a major impact on final performance. A clear trend across both EO-Res and EO-Mod is that simple linear addition of task vectors is insufficient, as evidenced by the consistently weak performance of TA. This indicates that EO-specialized LoRA adapters contain substantial task interference that cannot be resolved by naive vector composition alone. Conflict-aware methods such as TIES and DARE-TIES provide much stronger baselines, showing that suppressing incompatible updates is an important ingredient for EO merging. Their consistent improvements over TA in both benchmark groups suggest that interference among adapters is a central problem in EO model merging. However, the gap between these methods and the best-performing configurations remains noticeable, implying that parameter-level conflict mitigation alone is not sufficient to fully reconcile heterogeneous low-rank updates. Among all evaluated methods, TSV exhibits the strongest overall behavior, especially when combined with Core Space. Its consistent superiority across both EO-Res and EO-Mod suggests that preserving and recombining dominant low-rank directions is particularly effective for EO MLLMs. This result implies that, in EO, the internal structure of low-rank updates is highly informative, and methods that explicitly exploit singular vector geometry are better suited to handling adapter merging under heterogeneity.

\subsubsection{Role of Merging Space}
\begin{figure*}[!t]
  \centering
  \includegraphics[width=1\textwidth]{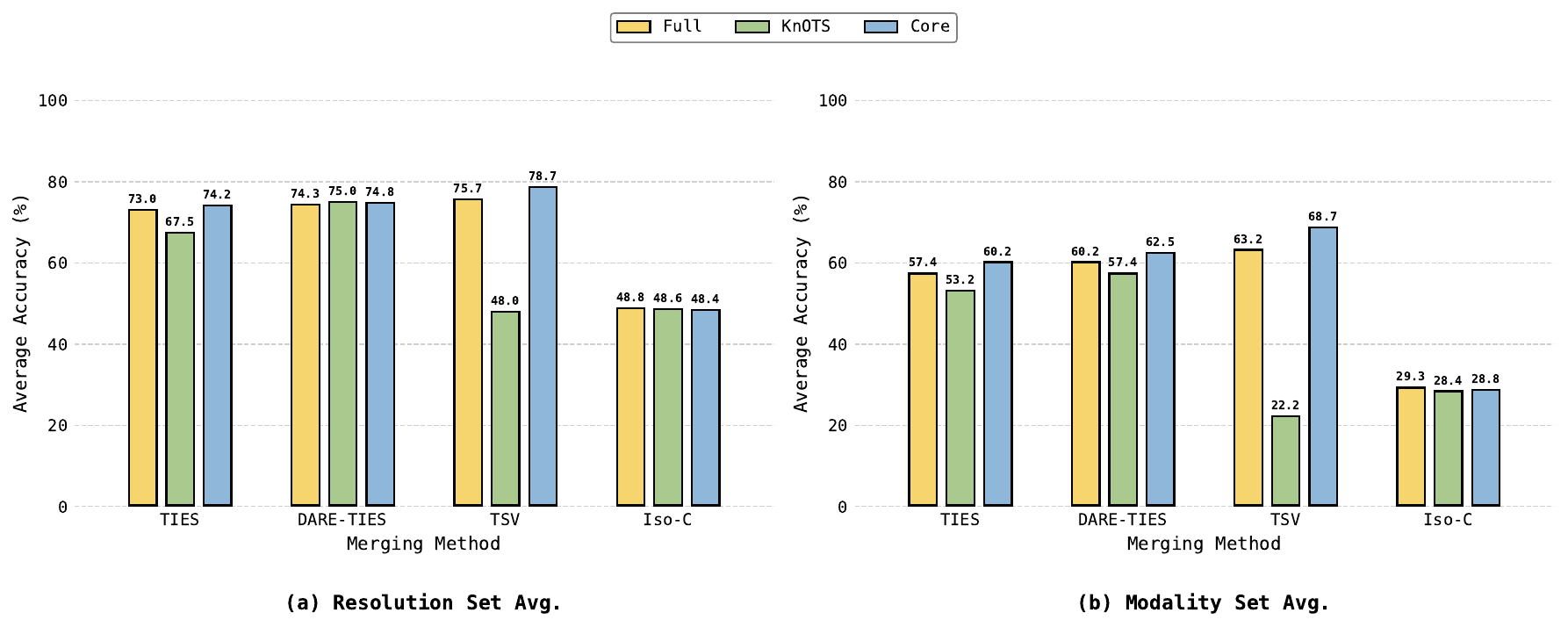}
  \caption{Effect of Merging Space on Different Merging Methods on the proposed EO-Res and EO-Mod datasets. \lia{The base MLLM is Qwen3-VL-2B-Instruct.}}
  \label{fig:sp}
\end{figure*}

\begin{figure*}[!t]
  \centering
  \includegraphics[width=1\textwidth]{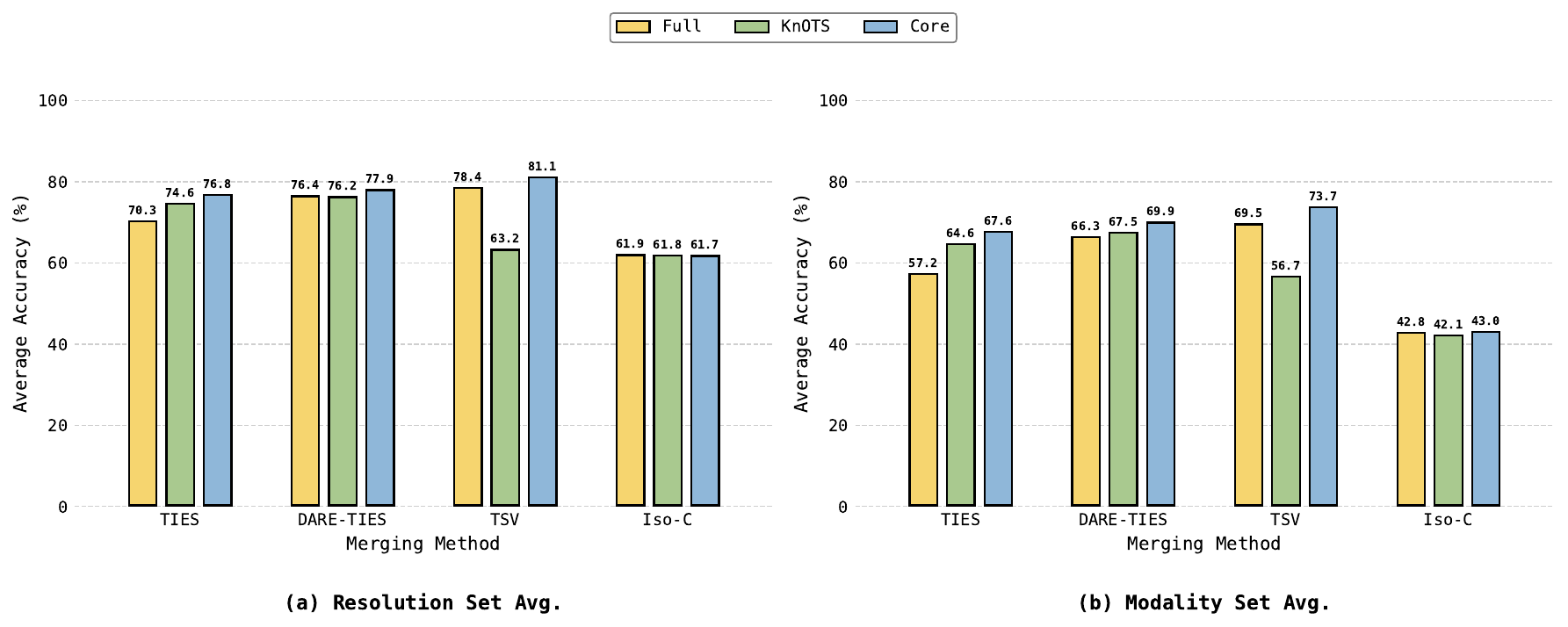}
  \caption{\lia{Effect of Merging Space on Different Merging Methods on the proposed EO-Res and EO-Mod datasets. The base MLLM is Qwen3-VL-4B-Instruct.}}
  \label{fig:sp2}
\end{figure*}

\lia{A consistent finding across both EO-Res and EO-Mod is that the choice of merging space has a strong influence on final performance (see Fig.~\ref{fig:sp} and Fig.~\ref{fig:sp2}). In particular, Core Space is often more effective than Full Space and KnOTS Space for several non-linear merging methods. The advantage is most evident for TSV, where Core Space yields the best performance on both benchmark groups. The strong performance of Core-TSV can be understood from the interaction between compact low-rank alignment and EO heterogeneity. Heterogeneous EO adapters may contain both transferable directions and domain-specific directions. The former encode reusable visual-language reasoning patterns, while the latter reflect sensor-specific physics, resolution-specific observability, or representation-specific artifacts. Full Space retains all update components and may therefore include more conflicting or redundant directions. By contrast, Core Space provides a compact aligned subspace that concentrates the merge on the most salient low-rank components. When combined with TSV, which explicitly preserves singular vector geometry, this compact alignment helps retain dominant task-relevant information while suppressing less reliable residual directions. This explains why Core-TSV is particularly suitable for heterogeneous EO adapters: it does not treat all low-rank update directions as equally reliable, but instead emphasizes compact and dominant directions that are more likely to be transferable across resolutions and modalities. At the same time, the gains from Core Space are not universal across all methods, indicating that merging space and merging method interact in a method-dependent manner rather than contributing independently. Therefore, the usefulness of a merging space should be assessed together with the behavior of the underlying merging operator, rather than in isolation.}

\begin{table}[!t]
\centering
\caption{\lia{Computational cost of different merging methods.}}
\label{tab:merging_time_full}
\begin{tabular}{lr}
\hline
Merging method & Time (s) \\
\hline
TA & 11.5 \\
TIES & 17.0 \\
KnOTS-TIES & 73.3 \\
Core-TIES & 201.8 \\
DARE-TIES & 14.8 \\
KnOTS-DARE-TIES & 59.0 \\
Core-DARE-TIES & 171.7 \\
TSV & 73.1 \\
KnOTS-TSV & 52.1 \\
Core-TSV & 166.2 \\
TIES+Iso-C & 13.0 \\
KnOTS-TIES+Iso-C & 56.5 \\
Core-TIES+Iso-C & 204.5 \\
DARE-TIES+Iso-C & 20.4 \\
KnOTS-DARE-TIES+Iso-C & 34.4 \\
Core-DARE-TIES+Iso-C & 197.3 \\
TSV+Iso-C & 21.1 \\
KnOTS-TSV+Iso-C & 28.1 \\
Core-TSV+Iso-C & 217.2 \\
Iso-C & 16.7 \\
KnOTS-Iso-C & 87.0 \\
Core-Iso-C & 194.6 \\
RobustMerge & 22.0 \\
\hline
\end{tabular}
\end{table}

\subsubsection{Practical Implications}
\lia{From a deployment perspective, our results suggest that model merging can be a viable strategy for reducing the operational cost of maintaining multiple EO-specialized MLLMs, but its effectiveness depends strongly on the target heterogeneity. For relatively moderate differences, such as some cross-resolution settings, merged models can retain a substantial portion of expert performance. For highly heterogeneous modality settings, however, the performance gap to single-task adapters remains large. In practice, this implies that merging is best viewed as a trade-off between \emph{unification} and \emph{specialization}: it reduces deployment complexity, but may still fall short of the accuracy of dedicated expert models. The single-task expert results provide a known-subset expert-selection reference related to adapter routing, where each test subset is evaluated using its corresponding specialized LoRA adapter. This preserves expert specialization but requires storing all adapters and assumes access to the correct resolution or modality identity at inference time. Learned task/modality classifiers and Mixture-of-Experts-style routers could relax this assumption, but they introduce additional training and routing modules. Thus, expert selection, routing-based integration, and static merging represent different trade-offs among specialization, deployment simplicity, and inference-time complexity. The computational comparison in Table~\ref{tab:merging_time_full} shows that different merging methods exhibit different efficiency profiles. Simple parameter-space merging methods generally incur very low merging overhead, while methods involving additional subspace construction require higher computation. Therefore, practical deployment should consider both accuracy and merging cost rather than accuracy alone. Among the tested methods, TSV in Core Space provides the most reliable overall behavior and a favorable performance-efficiency trade-off: although it is not the fastest option, its merging cost is still a one-time offline cost and is modest compared with retraining a unified EO MLLM or maintaining multiple specialized models. More broadly, the results suggest that successful EO model merging requires methods that are simultaneously aware of low-rank structure, subspace alignment, EO-specific heterogeneity, and computational efficiency.}

\section{Conclusion}

In this work, we presented the first systematic study of model merging for EO MLLMs. To support this investigation, we constructed a new benchmark that spans six spatial resolutions from 30~m to 0.01~m and six data modalities, including optical imagery, SAR imagery, infrared imagery, OSM maps, nDSM, and street-view imagery. \lia{Based on this benchmark, we independently fine-tuned 12 LoRA adapters on different MLLM backbones and evaluated a diverse set of merging methods across Full Space, KnOTS Space, and Core Space.} Our experiments show that model merging in EO is feasible, but substantially more challenging than in general-domain settings. In particular, both spatial resolution variation and modality heterogeneity introduce strong interference among LoRA adapters, with cross-modality merging proving more difficult than cross-resolution merging. Across all evaluated configurations, methods that explicitly exploit low-rank structure and benefit from aligned compact merging spaces achieve the strongest performance, with TSV in Core Space emerging as the most effective overall setup in our benchmark. Taken together, our results suggest that successful EO model merging cannot rely solely on generic parameter-space heuristics. Instead, it requires merging strategies that are aware of low-rank geometry, subspace alignment, and the distinctive heterogeneity of EO data across both scale and data modality. \lia{We hope that the benchmark introduced in this work will facilitate future research on unified, efficient, and scalable deployment of EO MLLMs. Building on this empirical foundation, future work could explore EO-aware merging algorithms that explicitly model modality gaps, sensing-specific representations, and scale-dependent observability. Another important direction is to extend the benchmark beyond image-language understanding to more diverse EO tasks, including dense grounding, segmentation, change analysis, captioning, and temporal reasoning, where structured outputs may require new merging formulations.}

\FloatBarrier
\bibliography{Reference}

\bibliographystyle{IEEEtran}

\end{document}